\documentclass[runningheads]{llncs}

\usepackage[T1]{fontenc}
\usepackage[vietnamese,english]{babel}
\usepackage{graphicx} 
\usepackage{float}
\usepackage{wrapfig}
\usepackage{needspace}
\usepackage{hyperref} 
\usepackage{tikz} 
\usetikzlibrary{arrows.meta, positioning, shapes.geometric, calc}
\usepackage{amsmath, amssymb, amsfonts} 
\usepackage{booktabs} 
\usepackage{textcomp}
\usepackage{xcolor}
\usepackage{caption} 
\usepackage{algorithmic}
\usepackage{tabularx}
\usepackage{pgfplots} 
\pgfplotsset{compat=1.18}
\usepackage{orcidlink}
\begin{document}

\title{VMathCube: A Structured Benchmark of Vietnamese Mathematics across Curricular and Cognitive Dimensions}
\author{
Minh Quang Tran\inst{1}\orcidID{0009-0004-7852-0193} \and
Thi Bich Ngoc Dong\inst{2}\orcidID{0009-0000-6039-6447} \and
Isaac Chen\inst{1}\orcidID{0009-0006-8984-5772} \and
Anh Duc Tran\inst{3}\orcidID{0009-0002-4390-9057} \and
Van Duc Cuong\inst{4}\orcidID{0009-0008-6700-1477}\thanks{Corresponding author.}
}

\institute{
Deerfield Academy, Deerfield, Massachusetts, USA \and
High School for the Gifted, Vietnam National University Ho Chi Minh City, Vietnam \and
University of Massachusetts Amherst, Amherst Center, Massachusetts, USA \and
Hanoi University of Science and Technology, Hanoi, Vietnam\\
\email{qtran28@deerfield.edu, hennessengocdong@gmail.com, ichen28@deerfield.edu, tranducanhmail@gmail.com, cuong.vd220021@sis.hust.edu.vn}
}

\authorrunning{Tran et al.}

\titlerunning{VMathCube}


\maketitle
\begin{abstract}
\vspace{-9pt}
Aggregate accuracy obscures where mathematical reasoning succeeds and how
performance varies with cognitive demand. We introduce \textbf{VMathCube}, a
curriculum-grounded benchmark of 2,400 authentic Vietnamese mathematics
problems spanning Grades 9--12, 10 domains, 38 subdomains, and three
cognitive-demand levels across 28 curriculum-valid Grade $\times$ Domain
cells. It combines curriculum-constrained annotation, human validation,
mathematical deduplication, and capacity-aware stratification to support
structured evaluation. Across evaluated LLMs, curriculum-level analysis
reveals substantial performance heterogeneity that aggregate scores hide.
Under matched curricular support, accuracy declines by approximately 40
percentage points from recognition to comprehension, while the
recognition-to-application gap varies by over 60 points across curriculum
cells. These findings suggest reasoning difficulties are unevenly distributed
across mathematical content, limiting the diagnostic value of a benchmark
score. VMathCube provides a foundation for identifying curricular weaknesses
and assessing whether model improvements extend across content and cognitive
demand.
\vspace{-3pt}

\end{abstract}

\vspace{-26pt}
\section{Introduction}
\vspace{-3pt}
\label{sec:introduction}

Large language models (LLMs) are rapidly advancing in mathematical reasoning \cite{ahn2024large,van2026revel}, yet we know surprisingly little about how reliably this capability transfers to Vietnamese mathematics \cite{do2026well,le2024vietnamese}. This matters beyond language coverage: mathematical competence in education is structured, with knowledge developing across grades, topics, and increasingly demanding forms of reasoning \cite{prama2025banglamath,srivatsa2025can}. Existing benchmarks collapse these dimensions into aggregate scores, making it difficult to distinguish broad mathematical competence from performance concentrated on particular problem types \cite{dakshit2026framework}. For Vietnamese, the absence of a curriculum-grounded evaluation leaves a fundamental question unanswered: where do modern LLMs succeed---and where do they fail---across the progression of mathematical knowledge and reasoning expected in Vietnamese education?

Answering this question requires more than translating existing math benchmarks or collecting additional Vietnamese problems. Translation preserves the structure of the source benchmark rather than the Vietnamese curriculum, while unconstrained collection can overrepresent frequent topics and reasoning patterns \cite{vinh2024novel,linh2025vlsp}. We instead argue for a diagnostic evaluation organized along three complementary axes: educational progression across Grades 9--12, mathematical knowledge across domains, and cognitive demand from recognition to application. Together, these dimensions provide a structured capability map for examining not only whether an LLM can solve Vietnamese mathematics, but also what it understands, at which curricular stage, and under what reasoning demands.

To this end, we introduce \textsc{VMathCube}, a curriculum-grounded benchmark
of 2,400 authentic Vietnamese mathematics problems, with 600 problems per
grade across Grades 9--12. Aligned with the Vietnamese General Education
Curriculum 2018 (GDPT 2018)~\cite{phan2024promoting}, \textsc{VMathCube}
covers 10 mathematical domains, 38 subdomains, and 28 curriculum-valid
Grade $\times$ Domain cells, with each problem annotated for
cognitive demand at the recognition, comprehension, or application level.
To preserve both curricular validity and diagnostic coverage, we construct
the benchmark through GPT-4o-assisted annotation with curriculum validation
and expert adjudication, strict quality assurance, Dual-View Mathematical
Deduplication (DVMD), and curriculum-constrained stratification.

We use \textsc{VMathCube} to characterize LLM performance across Grade $\times$ Domain $\times$ Cognitive Demand, revealing curricular variation and sensitivity to cognitive demand. \textsc{VMathCube} thus provides a structured resource for studying Vietnamese mathematical reasoning and LLM reliability in educational settings. 

Our contributions are threefold:
\vspace{-6pt}
\begin{itemize}
\vspace{-3pt}

\item \textbf{Curriculum-grounded benchmark.}
Introduce \textsc{VMathCube}, comprising 2,400 authentic Vietnamese
mathematics problems across Grades 9--12, 10 domains, and 38 subdomains,
jointly annotated across 28 curriculum-valid Grade $\times$ Domain
cells and three cognitive-demand levels.

\item \textbf{Curriculum-aware curation.}
Combine curriculum-constrained annotation, human adjudication,
quality filtering, dual-view deduplication, and capacity-aware
stratification to support curricular validity and diagnostic coverage,
with independent audits of annotation and grading reliability.

\item \textbf{Structured capability diagnosis.}
Show across four LLMs that stable aggregate rankings conceal
curricular heterogeneity and demand-specific model orderings,
while accuracy gaps across cognitive-demand levels vary substantially
by curriculum region.

\end{itemize}

\vspace{-3pt}
\section{Related Work}
\vspace{-3pt}
\label{sec:related_work}

\textbf{Mathematical reasoning benchmarks.}
LLM mathematical reasoning is commonly evaluated with benchmarks such as
GSM8K~\cite{cobbe2021training} and MATH~\cite{hendrycks2021math}, while
multilingual extensions such as MGSM~\cite{shi2022language} examine
cross-lingual transfer. These benchmarks have been central to measuring
problem-solving progress, but are primarily organized by problem set, subject,
or difficulty rather than by the structure of a specific educational
curriculum. VMathCube instead treats evaluation as a structured diagnostic
problem over educational progression, mathematical content, and reasoning
demand.

\noindent\textbf{Vietnamese mathematical reasoning.}
Vietnamese mathematical reasoning has recently received greater attention.
ViMath-Bench~\cite{vinh2024novel} evaluates problems collected from Vietnamese
educational resources, while VNHS-GE~\cite{dao2023vnhsge} provides an
examination-based benchmark spanning multiple high-school subjects. These
resources establish important foundations for Vietnamese LLM evaluation, but
do not jointly organize mathematics by grade, content hierarchy, and cognitive
demand. VMathCube complements them with a fine-grained diagnostic structure
designed specifically for Vietnamese mathematics.

\noindent\textbf{Curriculum-aware evaluation.}
Recent benchmarks increasingly incorporate educational structure.
BanglaMATH~\cite{prama2025banglamath} evaluates reasoning across Grades 6--8,
\cite{stamenkova2025large} studies Grade-10 national mathematics assessments,
and MathBench~\cite{liu2024mathbench} organizes mathematics hierarchically
across educational levels and knowledge categories. These efforts improve
curricular resolution, but grade and content mainly characterize what
is assessed; they do not fully capture how deeply that knowledge must
be applied. VMathCube brings these dimensions together through joint
Grade $\times$ Domain $\times$ Cognitive Demand annotation, enabling analysis
of performance variation that is difficult to observe from aggregate scores
alone.

\vspace{-14pt}
\section{Methodology}
\vspace{-6pt}
\label{sec:methodology}

\vspace{-3pt}
\subsection{Overview}
\label{subsec:overview}

\begin{figure}[H]
    \centering
    \includegraphics[width=\textwidth]{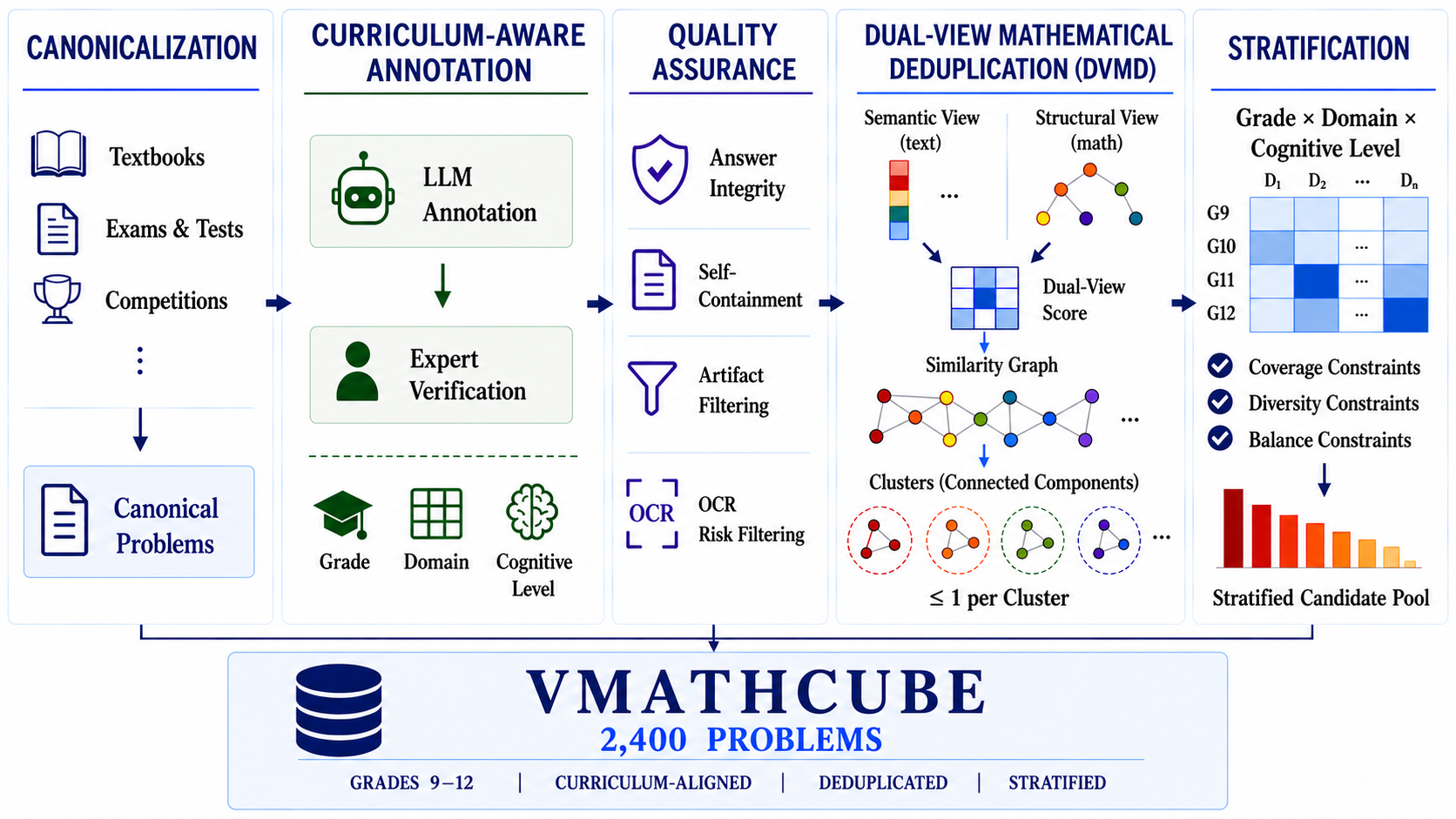}
  \caption{\textbf{\textsc{VMathCube} construction pipeline.}
Candidate problems are progressively canonicalized, curriculum-aligned,
quality-filtered, deduplicated, and stratified, with validity and uniqueness
strictly enforced before coverage objectives to yield the final 2,400-problem benchmark.}
\vspace{-12pt}
    \label{fig:vietalpha-pipeline}
\end{figure}

We construct \textsc{VMathCube} through a curriculum-grounded curation
pipeline that converts heterogeneous educational problems into a valid,
non-redundant, and diagnostically structured benchmark. As shown in
Fig.~\ref{fig:vietalpha-pipeline}, the pipeline comprises five stages:
canonicalization, curriculum-aware annotation, strict quality assurance,
Dual-View Mathematical Deduplication (DVMD), and curriculum-constrained
stratification. At the dataset level, the construction follows
\begin{equation}
\resizebox{0.92\linewidth}{!}{$\displaystyle
\mathcal{D}_{\mathrm{raw}}
\xrightarrow{\mathrm{canonicalize}}
\mathcal{D}_{\mathrm{can}}
\xrightarrow{\mathrm{annotate}}
\mathcal{D}_{\mathrm{ann}}
\xrightarrow{\mathrm{QA}}
\mathcal{D}_{\mathrm{valid}}
\xrightarrow{\mathrm{DVMD}}
\mathcal{D}_{\mathrm{unique}}
\xrightarrow{\mathrm{stratify}}
\mathcal{B}
$}
\end{equation}
where each annotated item is
$\mathbf{z}_i=(\tilde{x}_i,g_i,d_i,s_i,c_i)$, with grade, domain,
subdomain, and cognitive-demand labels, and $|\mathcal{B}|=2400$.
Quality assurance first restricts the pool to reliable, curriculum-valid
items; DVMD removes semantic and mathematical-structural redundancy;
stratification operates only on the resulting unique pool. The ordering is deliberate: coverage objectives never override validity or
uniqueness. Stratification therefore preserves curriculum-valid support while
enforcing exact grade balance (600 problems per grade) and capacity-aware
coverage across cognitive demand, response format, and source track.

\vspace{-3pt}
\subsection{Curriculum-Aware Construction and Annotation}
\vspace{-3pt}
\label{subsec:annotation}

\vspace{-3pt}
\paragraph{Source canonicalization.}
We curate authentic Vietnamese mathematics problems from textbooks, school
examinations, and advanced academic materials. Mathematical expressions are
canonicalized into LaTeX and essential tables into text, while items requiring
unavailable visual context are excluded, yielding self-contained problems that
preserve their mathematical content and provenance.

\vspace{-6pt}
\paragraph{Curriculum-constrained semantic annotation.}
Each candidate is aligned with GDPT 2018 along three axes: grade, mathematical
content, and cognitive demand. Content is organized hierarchically into
10 domains and 38 subdomains, while cognitive demand follows a three-level hierarchy of increasing reasoning
requirements: recognition, comprehension, and application. Rather than unrestricted classification, annotation
is constrained by the curriculum. Let $\mathcal{L}_g$ denote the
domain--subdomain labels permitted for grade $g$. For item $x_i$ in grade
$g_i$, GPT-4o proposes $\hat{\ell}_i=(\hat{d}_i,\hat{s}_i)$ and a
cognitive-demand label, and the content assignment is retained only if
$\hat{\ell}_i\in\mathcal{L}_{g_i}$. This curriculum mask excludes incompatible
assignments, leaving 28 admissible Grade $\times$ Domain cells out of 40.

\vspace{-6pt}
\paragraph{Cognitive-demand rubric.}
Labels reflect the primary reasoning required, not answer length or amount of
calculation. Recognition recalls or identifies an explicitly cued fact or
routine; comprehension interprets conditions to select a familiar procedure;
and application adapts a multi-step approach in a non-routine setting. For
mixed tasks, we assign the highest process essential to a correct solution.


We combine deterministic metadata extraction, GPT-4o-assisted semantic
labeling, and rule-based curriculum validation. Assignments that violate the
curriculum taxonomy or remain ambiguous after validation undergo expert
adjudication rather than automatic retention. This design uses the
LLM for scalable semantic interpretation while keeping curricular authority
outside the model.

\vspace{-9pt}
\subsection{Strict Quality Assurance}
\vspace{-3pt}
\label{subsec:quality}

Strict quality assurance ensures that each benchmark instance is
reliable and that annotation or source errors are not mistaken for model
failures. Admissibility is governed by non-compensatory quality requirements. For candidate $x_i$, let $q_i^{(k)}\in\{0,1\}$ indicate whether
it satisfies quality criterion $k$. Eligibility is determined by the
following rule, which requires all quality criteria to be satisfied:
$q_i=\prod_{k\in\mathcal{K}} q_i^{(k)}=1$, with
$\mathcal{K}=\{\mathrm{ans},\mathrm{self},\mathrm{form},\mathrm{OCR},\mathrm{cons}\}$,
where the gates verify, respectively, answer validity, self-contained
answerability, structural well-formedness, OCR reliability, and annotation
consistency. The conjunctive formulation is
non-compensatory: failure of any gate excludes the candidate,
irrespective of its contribution to benchmark coverage. Operationally, we reject instances with missing or invalid reference answers;
insufficient textual context or dependence on unavailable visual information;
malformed LaTeX, leaked solutions, or structural artifacts; and inconsistent
annotations. For OCR-derived content, only candidates marked
\texttt{ocr\_typo\_risk = none} are retained. The surviving set is defined as $\mathcal{D}_{\mathrm{valid}}
=
\{x_i\in\mathcal{D}:q_i=1\}.$
Importantly, no downstream
stratification target can restore a rejected instance, preventing coverage
objectives from trading benchmark integrity for distributional balance.

\vspace{-6pt}
\subsection{Dual-View Mathematical Deduplication}
\vspace{-3pt}

After quality filtering, we remove redundancy from $D_{\mathrm{valid}}$.
Surface similarity alone is insufficient: equivalent problems may differ in
wording or notation, whereas distinct problems may share similar templates.
We therefore use Dual-View Mathematical Deduplication (DVMD), requiring
agreement between semantic and mathematical-structural similarity.

\vspace{-6pt}
\paragraph{Semantic view.}
Each canonicalized problem $x_i$ is embedded with
\texttt{BAAI/bge-m3}, and semantic similarity is
$s^{\mathrm{text}}_{ij}=\cos(e_i,e_j)$.

\vspace{-6pt}
\paragraph{Mathematical-structure view.}
Let $\mathcal{M}(x_i)$ denote the extracted mathematical spans. We obtain
$m_i=\mathcal{N}(\mathcal{M}(x_i))$ by canonicalizing equivalent \LaTeX{}
operators and delimiters, removing presentation-only formatting, and renaming
symbolic variables by order of first occurrence while preserving numerical
constants, operators, relations, and expression order. Structural similarity is
$s^{\mathrm{math}}_{ij}
=1-d_{\mathrm{lev}}(m_i,m_j)/\max(|m_i|,|m_j|)$,
where $d_{\mathrm{lev}}$ is token-level Levenshtein distance. Pairs lacking
extractable mathematical structure are not automatically merged.

\vspace{-6pt}
\paragraph{Dual-view agreement.}
A candidate pair $(i,j)$ is marked redundant only when both views agree:
$D_{ij}=\mathbb{I}[s^{\mathrm{text}}_{ij}\geq\tau_{\mathrm{text}}
\land s^{\mathrm{math}}_{ij}\geq\tau_{\mathrm{math}}]$,
with $\tau_{\mathrm{text}}=0.92$ and $\tau_{\mathrm{math}}=0.90$.
This conjunctive rule is precision-oriented: either view alone
can conflate distinct problems semantically related or structurally
similar, whereas agreement between both provides stronger evidence of
redundancy. This is important for benchmark construction, where a false merge
removes valid evaluation content. Accepted pairs form edges in a redundancy graph over $D_{\mathrm{valid}}$.
Because pairwise similarity is not necessarily transitive, connected
components are treated as provisional duplicate groups and reviewed for
over-merging before consolidation. Retaining one representative per confirmed
group reduces $|D_{\mathrm{valid}}|=12{,}891$ to
$|D_{\mathrm{unique}}|=11{,}989$, removing 902 redundant items ($7.0\%$).

\vspace{-9pt}
\subsection{Curriculum-Constrained Stratification}
\vspace{-6pt}
\label{subsec:stratification}

After quality assurance and DVMD, stratification operates exclusively on the
valid, non-redundant pool $\mathcal{D}_{\mathrm{unique}}$. Authentic educational
data exhibit inherent imbalance:
curriculum-valid Grade $\times$ Domain cells differ in available
capacity. Random sampling would inherit this imbalance, whereas naive uniform
sampling would require over-sampling sparse cells or populating
curriculum-invalid regions. We use capacity-aware hierarchical
stratification. For grade $g$ and curriculum-valid domain $d$, let
$n_{g,d}$ denote the number of eligible unique problems in
$\mathcal{D}_{\mathrm{unique}}$, and let $\mathcal{D}_g$ denote the set of
domains applicable to grade $g$. Grade-specific allocation follows the
capacity-constrained rule $t_{g,d}=\min\!\left(n_{g,d},\lambda_g\right)$,
with $\sum_{d\in\mathcal{D}_g} t_{g,d}=600$,
where $\lambda_g$ is the grade-specific allocation level. When all
curriculum cells have sufficient capacity, this produces an approximately
balanced allocation across domains. When a cell is sparse, its allocation is
capped at the available capacity $n_{g,d}$, and the remaining budget is
redistributed among the other curriculum-valid domains. This allocation is applied only over the 28 Grade $\times$ Domain cells
permitted by GDPT 2018; curriculum-invalid cells receive zero allocation.
Response formats comprise free-response and objective-response problems.
Within each resulting curriculum cell, we further stratify over cognitive
demand, response formats, and source tracks, prioritizing broad diagnostic
coverage while targeting approximately 70\% free-response problems.

Importantly, these secondary targets are capacity constrained, not hard
quotas. If the eligible pool cannot satisfy a target without violating
curricular validity or uniqueness, we preserve the feasible distribution
rather than duplicate, synthesize, or reassign problems across curriculum
cells. Thus, the final benchmark satisfies $|\mathcal{B}_g|=600,
\qquad
g\in\{9,10,11,12\},
\qquad
|\mathcal{B}|=2400,$ while retaining the curriculum's natural support. Stratification thus follows constrained allocation rather than post-hoc balancing:
curriculum structure determines admissible cells, available capacity determines
each region's representation, and secondary attributes determine composition
only within that feasible space.

\Needspace{20\baselineskip}
\vspace{-3pt}
\subsection{Annotation Reliability}
\vspace{-3pt}
\label{subsec:annotation-reliability}

\begin{wraptable}{r}{0.52\textwidth}
\vspace{-0.1\baselineskip}
\centering
\small
\setlength{\tabcolsep}{3pt}
\caption{\textbf{Annotation reliability} on 300 stratified items.
Human agreement is between independent annotators; Pipeline--Reference
agreement is measured against adjudicated labels. $\kappa$ is weighted for
cognitive demand.}
\label{tab:annotation_validation}
\resizebox{\linewidth}{!}{%
\begin{tabular}{@{}lccc@{}}
\toprule
Dimension & Human Agr. & $\kappa$ & Pipeline--Ref. \\
\midrule
Grade            & 99.3 & .99 & 99.7 \\
Domain           & 96.7 & .95 & 96.0 \\
Subdomain        & 91.7 & .90 & 90.7 \\
Cognitive Demand & 99.3 & .99 & 99.7 \\
\bottomrule
\end{tabular}%
}
\end{wraptable}

To assess annotation reliability, we independently audited 300 stratified
benchmark items. Two student annotators, both prize winners in Vietnam's
national mathematics competition for high-school students, independently
assigned grade, domain, subdomain, and cognitive-demand labels. They followed
the same curriculum-based annotation guidelines and the cognitive-demand
rubric in Section~\ref{subsec:annotation}, while remaining blinded to the
pipeline outputs. An independent adjudicator reviewed disagreements to
establish the human reference labels. Human--human agreement measures the
reproducibility of the annotation scheme, whereas pipeline--reference
agreement measures consistency with the adjudicated labels.
Table~\ref{tab:annotation_validation} reports agreement across annotation
dimensions. For cognitive demand, human agreement is 99.3\% ($\kappa=.99$),
and pipeline--reference agreement is 99.7\%.

\vspace{-3pt}
\section{Experiments}
\vspace{-3pt}
\label{sec:experiments}

\vspace{-3pt}
\subsection{Setup}
\vspace{-3pt}
\label{sec:empirical_evaluation}

\vspace{-3pt}
\paragraph{Protocol.}
We evaluate GPT-4o, DeepSeek-V3, Qwen3-235B, and Llama~4 Maverick on 2,400
benchmark items using the same short-answer prompt, with curriculum and
cognitive-demand labels hidden from solvers. Responses are graded for
mathematical equivalence against the reference answer by GPT-4.1 with solver
identity masked.
Although the prompt requests short answers, responses may include
intermediate calculations or formulas. We retain the complete generated
responses for error analysis, while benchmark accuracy is determined by the
mathematical equivalence of the final answers to the reference answers.

\begin{wraptable}[13]{r}{0.62\textwidth}
\centering
\scriptsize
\captionsetup{font=small}
\caption{\textbf{Human validation of automatic grading} on 300 stratified
responses (75 per solver). Unweighted TP/FP/FN/TN vs.\ the adjudicated
human reference; Agree~$=({\mathrm{TP}+\mathrm{TN}})/n$, $\kappa$~=~Cohen's kappa.}
\label{tab:judge_validation}
\setlength{\tabcolsep}{2.5pt}
\resizebox{0.98\linewidth}{!}{%
\begin{tabular}{@{}lcccccc@{}}
\toprule
Responses & TP & FP & FN & TN & Agree & $\kappa$ \\
\midrule
GPT-4o            & 37  & 1 & 1 & 36  & 97.3 & .95 \\
DeepSeek-V3       & 36  & 1 & 2 & 36  & 96.0 & .92 \\
Qwen3-235B        & 35  & 2 & 1 & 37  & 96.0 & .92 \\
Llama~4 Maverick  & 36  & 2 & 1 & 36  & 96.0 & .92 \\
Overall           & 144 & 6 & 5 & 145 & 96.3 & .93 \\
\bottomrule
\end{tabular}%
}
\end{wraptable}

We independently validate this grader on a stratified sample of 300 responses
(75 per solver), covering cognitive-demand levels, response formats, and
automatic outcomes. Two mathematically proficient student annotators, blinded
to both solver identity and the automatic verdict, independently judge answer
equivalence. We adjudicate disagreements to form a human reference.



\vspace{-9pt}
\paragraph{Grading reliability.}
Table~\ref{tab:judge_validation} reports the raw confusion matrices.
Pooled over all 300 audited responses, the automatic grader matches the
adjudicated human reference on $289/300=96.3\%$ of cases ($\kappa=.93$),
with $6$ false positives ($2.0\%$) and $5$ false negatives ($1.7\%$).
Per-solver agreement is comparable ($73/75$ for GPT-4o; $72/75$ for the
other three). These are unweighted sample statistics under the stratified
audit design, not prevalence-weighted population estimates.
The audit validates the frozen grading procedure only; all benchmark results
use its automatic verdicts over the complete evaluation set.

\vspace{-3pt}
\paragraph{Research questions.}
Our evaluation addresses three research questions:

\vspace{-9pt}
\begin{itemize}
    \item \textbf{RQ1: Curricular variation.}
    How much does performance vary across curriculum-valid
    Grade $\times$ Domain cells?

    \item \textbf{RQ2: Conditional cognitive-demand association.}
    How does accuracy vary by cognitive-demand level after matching
    Grade $\times$ Domain support?

    \item \textbf{RQ3: Curriculum–demand interaction.} Does the cognitive-demand penalty vary systematically across Grade $\times$ Domain regions, and is this structure consistent across models?
\end{itemize}
\vspace{-11pt}


\vspace{-12pt}
\subsection{RQ1: Curricular Variation}
\vspace{-3pt}
\label{sec:rq1}

\textbf{Aggregation robustness.}
Because the 28 curriculum-valid Grade $\times$ Domain cells vary substantially
in size, we first test whether the benchmark-level comparison depends on
how performance is aggregated. We consider three complementary schemes: micro
accuracy, which weights each item equally; cell-macro accuracy, which assigns
equal weight to each valid Grade $\times$ Domain cell; and domain-macro
accuracy, which weights mathematical domains equally. 



\Needspace{15\baselineskip}
\begin{wraptable}{r}{0.68\textwidth}
\vspace{-2pt}
\centering
\scriptsize
\captionsetup{font=small}
\caption{\textbf{Aggregation robustness.}
Accuracy under item-, curriculum-cell-, and domain-level weighting.}
\label{tab:aggregation}

\setlength{\tabcolsep}{2.5pt}
\begin{tabular*}{\linewidth}{@{\extracolsep{\fill}}lrrrr@{}}
\toprule
Weighting & GPT-4o & DeepSeek-V3 & Qwen3-235B & Llama~4 \\
\midrule
Micro        & 45.1 & 52.6 & 54.9 & 53.2 \\
Cell-macro   & 45.1 & 52.4 & 55.5 & 53.3 \\
Domain-macro & 45.0 & 52.8 & 54.9 & 53.1 \\
\bottomrule
\end{tabular*}
\end{wraptable}
Despite cell sizes
ranging from 15 to 116 items, the ranking is remarkably stable:
GPT-4o scores $45.1\%$, $45.1\%$, and $45.0\%$; DeepSeek-V3 scores
$52.6\%$, $52.4\%$, and $52.8\%$; Qwen3-235B scores
$54.9\%$, $55.5\%$, and $54.9\%$; and Llama~4 Maverick scores
$53.2\%$, $53.3\%$, and $53.1\%$ (Table~\ref{tab:aggregation}).
Within-model shifts across weightings stay within $0.6$\,pp, so the aggregate
ordering is robust to substantial changes in weighting rather than an artifact
of benchmark composition.

\begin{wrapfigure}[23]{R}{0.43\textwidth}
\vspace{-\baselineskip}
\centering
\includegraphics[width=\linewidth]{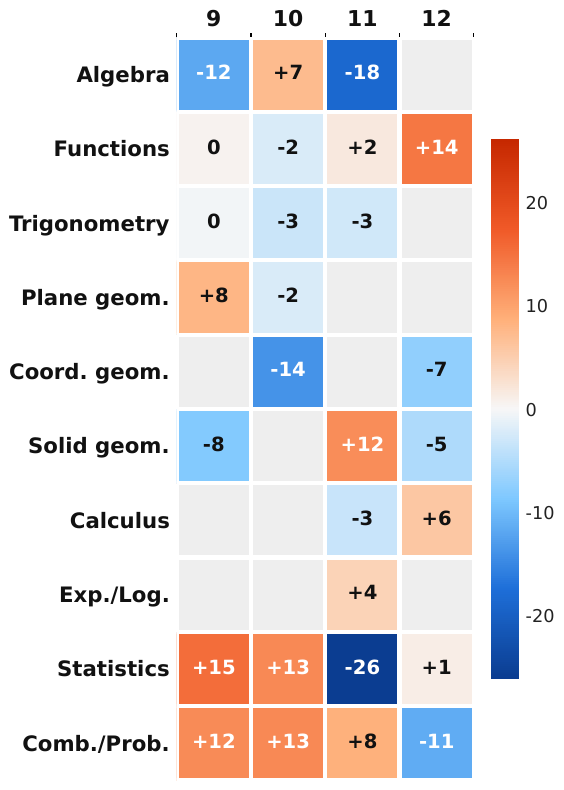}
\caption{\textbf{GPT-4o curriculum profile.}
Cell-relative accuracy $\delta_{g,d}$ (pp); blank cells are curriculum-invalid.}
\label{fig:curriculum_map}
\vspace{-3.5\baselineskip}
\end{wrapfigure}


\noindent\textbf{Curricular dispersion.}
To distinguish overall ability from where that ability is expressed in the
curriculum, we measure each Grade~$\times$~Domain cell relative to the model's
own curriculum-wide baseline. For model $m$, let $A_{m,g,d}$ denote accuracy
in curriculum-valid cell $(g,d)\in\Omega$, and define the equal-cell mean as
$\bar{A}^{\mathrm{curr}}_m
=|\Omega|^{-1}\sum_{(g,d)\in\Omega}A_{m,g,d}$.
The curriculum-relative deviation $\delta_{m,g,d}=A_{m,g,d}-\bar{A}^{\mathrm{curr}}_m$ indicates whether performance in a cell lies above ($\delta>0$) or below
($\delta<0$) that model's typical performance across the curriculum. We
summarize the magnitude of this heterogeneity by the across-cell standard
deviation. $\sigma_m^{\mathrm{curr}}
=
\sqrt{
\frac{1}{|\Omega|}
\sum_{(g,d)\in\Omega}
\delta_{m,g,d}^{2}
}.
\label{eq:curricular-dispersion}
$ GPT-4o spans $19.0\%$--$60.5\%$ accuracy across the 28 valid cells, with
$\sigma^{\mathrm{curr}}=10.3$\,pp; DeepSeek-V3, Qwen3-235B, and Llama~4 Maverick
show comparable curricular heterogeneity ($9.8$\,pp, $10.0$\,pp, and $10.4$\,pp).
More revealing than the overall spread is its
structure. Figure~\ref{fig:curriculum_map} shows that performance within the
same broad domain can change sharply across curricular stages. For GPT-4o,
Statistics lies $+15.3$\,pp above its curriculum mean in Grade~9 but
$-26.1$\,pp below it in Grade~11, a $41.4$\,pp relative shift. Grade~10
Coordinate Geometry ($-13.7$\,pp) and Grade~9 Algebra ($-11.8$\,pp) form
additional localized deficits. These patterns show that neither grade nor
domain alone adequately characterizes model performance: competence is
unevenly distributed across regions of the Vietnamese curriculum.
VMathCube's Grade~$\times$~Domain coverage makes this structure visible,
rather than averaging it into a subject- or benchmark-level score.

\noindent\textbf{Cross-model curricular concordance.} The substantial dispersion above raises a natural question: does VMathCube
expose a reproducible curricular structure, or merely solver-specific
variation? As a primary pairwise check, we compare the complete curriculum-relative profiles of GPT-4o and DeepSeek-V3,
$\boldsymbol{\delta}_m=
\{\delta_{m,g,d}\}_{(g,d)\in\Omega}$ over all 28 valid cells.
Because $\delta_{m,g,d}$ removes each model's curriculum-wide mean, agreement
reflects similarity in where performance rises or falls across the
curriculum, independent of overall accuracy. We quantify this agreement by the Pearson correlation
$r_{\mathrm{curr}}
=\mathrm{corr}(\boldsymbol{\delta}_{G},
\boldsymbol{\delta}_{D})$
and the mean absolute profile difference
$M_{\mathrm{curr}}
=|\Omega|^{-1}\sum_{(g,d)\in\Omega}
|\delta_{G,g,d}-\delta_{D,g,d}|$. The two solvers recover a strongly aligned curricular landscape
($r_{\mathrm{curr}}=0.995$; $M_{\mathrm{curr}}=0.8$\,pp),
well above chance under profile permutation ($p<10^{-5}$).
The agreement spans both favorable and difficult regions:
Grade~10 Combinatorics/Probability is similarly above each model's curriculum
mean ($+12.5/+12.4$\,pp for GPT-4o/DeepSeek-V3), whereas Grade~11 Statistics
forms the largest shared deficit ($-26.1/-27.4$\,pp).
Localized departures remain, but they occur within a common curricular
landscape rather than defining separate profiles.

\begin{wraptable}{r}{0.48\textwidth}
\centering
\small
\captionsetup{font=small}
\caption{\textbf{Curricular profile concordance} over all 28 valid cells.}
\label{tab:curriculum_concordance}
\setlength{\tabcolsep}{5pt}
\begin{tabular*}{\linewidth}{@{\extracolsep{\fill}}lr}
\toprule
\textbf{Measure} & \textbf{Value} \\
\midrule
$r_{\mathrm{curr}}$ & $0.995$ \\
$M_{\mathrm{curr}}$ & $0.8$\,pp \\
Permutation $p$ & $<10^{-5}$ \\
\bottomrule
\end{tabular*}
\end{wraptable}

This concordance strengthens the central diagnostic claim of VMathCube:
its Grade~$\times$~Domain structure captures reproducible variation across
the Vietnamese high-school curriculum, rather than arbitrary fragmentation
of a benchmark score. Together with the preceding dispersion result, it shows
that broad curricular coverage is informative in two ways: it exposes
substantial local heterogeneity and identifies which of those patterns persist
across independently evaluated models.


\vspace{-3pt}
\subsection{RQ2: Conditional Association with Cognitive Demand}
\vspace{-3pt}
\label{sec:rq2}

\begin{figure}[H]
\centering
\includegraphics[width=\textwidth]{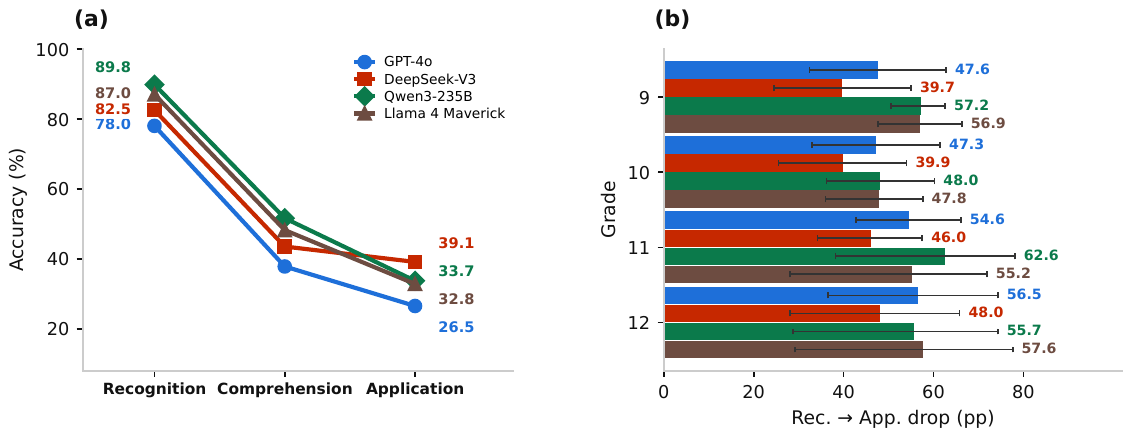}
\caption{\textbf{Accuracy by cognitive demand.}
\textbf{(a)} Cell-macro accuracy across demand levels for GPT-4o,
DeepSeek-V3, Qwen3-235B, and Llama~4 Maverick.
\textbf{(b)} Recognition$\rightarrow$Application accuracy difference by grade.
Whiskers denote 95\% bootstrap CIs.}
\vspace{-9pt}

\label{fig:cognitive}
\end{figure}

RQ2 estimates the conditional association between cognitive-demand level and
accuracy after matching the curricular structure from RQ1. We compare the
$|\Omega|=28$ Grade~$\times$~Domain cells containing three demand
levels and weight each cell equally:
$\bar{A}_{m,c}
=|\Omega|^{-1}\sum_{(g,d)\in\Omega}A_{m,g,d,c}$.
This equalizes curricular support, but demand levels still contain different
items. Figure~\ref{fig:cognitive}a shows lower cell-macro accuracy at higher
labeled demand levels across models: GPT-4o follows
$78.0\rightarrow37.8\rightarrow26.5$, DeepSeek-V3 follows
$82.5\rightarrow43.5\rightarrow39.1$, Qwen3-235B follows
$89.8\rightarrow51.6\rightarrow33.7$, and Llama~4 Maverick follows
$87.0\rightarrow48.2\rightarrow32.8$.
The largest adjacent-level difference is Recognition$\rightarrow$Comprehension
($-40.2/-39.0/-38.2/-38.8$\,pp); the Comprehension$\rightarrow$Application difference is
smaller ($-11.3/-4.4/-17.9/-15.4$\,pp). The profiles separate at the highest demand,
where DeepSeek-V3 has the higher Application point estimate.
Figure~\ref{fig:cognitive}b shows Recognition$\rightarrow$Application
differences in every grade rather than in a single curricular stage.
Thus, after matching Grade~$\times$~Domain composition, cognitive-demand
level is systematically associated with accuracy; this comparison does not
identify a causal effect of demand.

\vspace{-3pt}


\Needspace{18\baselineskip}
\vspace{-9pt}

\subsection{RQ3: Curriculum--Demand Interaction}
\label{sec:rq3}

\vspace{-3pt}
\begin{wraptable}[9]{r}{0.55\textwidth}
\centering
\small
\caption{\textbf{Curriculum heterogeneity of the cognitive-demand penalty.}}
\label{tab:demand_interaction}
\setlength{\tabcolsep}{3pt}

\resizebox{\linewidth}{!}{%
\begin{tabular}{@{}lrrr@{}}
\toprule
\textbf{Model}
& $\boldsymbol{\sigma^{\mathrm{pen}}}$ (pp)
& \textbf{95\% CI}
& $\boldsymbol{p_{\mathrm{int}}}$ \\
\midrule
GPT-4o
& $20.5$ & $[16.6,\ 23.5]$ & $<10^{-4}$ \\
DeepSeek-V3
& $23.0$ & $[18.6,\ 26.3]$ & $<10^{-4}$ \\
Qwen3-235B
& $24.0$ & $[19.5,\ 27.6]$ & $<10^{-4}$ \\
Llama~4 Maverick
& $25.6$ & $[21.0,\ 29.2]$ & $<10^{-4}$ \\
\bottomrule
\end{tabular}%
}
\end{wraptable}

RQ2 identifies an average association between cognitive demand and
accuracy; RQ3 asks whether this association is consistent across the
curriculum or concentrated in particular regions.
For model $m$ and curriculum cell $(g,d)$, we define the
Recognition--Application accuracy gap as
$P_{m,g,d}=A_{m,g,d,\mathrm{Rec}}-A_{m,g,d,\mathrm{App}}$
and summarize its observed cross-cell dispersion by
$\sigma_m^{\mathrm{pen}}
=\operatorname{sd}_{(g,d)\in\Omega}(P_{m,g,d})$. To test whether demand associations vary across curriculum cells
on the log-odds scale, we fit each model's item-level correctness
outcomes using an additive specification,
$M_0:\operatorname{logit}p_i=\alpha_{g_i,d_i}+\beta_{c_i}$,
and an interaction specification,
$M_1:\operatorname{logit}p_i=
\alpha_{g_i,d_i}+\beta_{c_i}+\gamma_{g_i,d_i,c_i}$.
We calibrate the likelihood-ratio statistic using 10{,}000
parametric-bootstrap replicates under $M_0$.
Confidence intervals for $\sigma_m^{\mathrm{pen}}$ use
10{,}000 item-level bootstrap resamples stratified by
Grade~$\times$~Domain~$\times$~Demand. Observed gap dispersion is substantial: $20.5$\,pp for GPT-4o
(95\% CI $[16.6,23.5]$), $23.0$\,pp for DeepSeek-V3
($[18.6,26.3]$), $24.0$\,pp for Qwen3-235B
($[19.5,27.6]$), and $25.6$\,pp for Llama~4 Maverick
($[21.0,29.2]$). The additive null is rejected for all four models
($p_{\mathrm{int}}<10^{-4}$), supporting curriculum-dependent
demand associations. For GPT-4o and DeepSeek-V3, respectively,
gap point estimates reach $84.4$ and $80.5$\,pp in Grade~12
Coordinate Geometry and $78.6$ and $76.4$\,pp in Grade~11
Exponentials and Logarithms, compared with $17.2$ and $6.0$\, pp
in Grade~9 Algebra.

Thus, the average demand gradient in RQ2 conceals curriculum-specific
Recognition\allowbreak--\allowbreak Application gaps differing by more than $60$\,pp.
Their distribution is closely aligned between GPT-4o and DeepSeek-V3
($r_{\mathrm{pen}}=0.998$; 95\% CI $[0.996,0.999]$;
permutation $p<10^{-4}$).
This complements RQ1: $r_{\mathrm{curr}}$ measures agreement in
curricular performance profiles, whereas $r_{\mathrm{pen}}$ captures
similarity in demand-gap patterns across cells.
\textsc{VMathCube} therefore reveals a shared
Curriculum~$\times$~Demand pattern across these two models,
identifying specific curricular regions where application performance
falls furthest below recognition.

\vspace{-6pt}
\paragraph{Implications.}
Together, the three RQs show that stable aggregate rankings conceal
curricular heterogeneity (RQ1), higher cognitive demand is associated
with lower accuracy under matched curricular support (RQ2), and this
association varies across curriculum regions (RQ3).
\textsc{VMathCube} therefore reveals where models struggle and how
those weaknesses vary with reasoning demand, enabling evaluation
beyond a single score.

\vspace{-6pt}

\subsection{Error Analysis}
\label{sec:error_analysis}

To move beyond where performance degrades, we examine how GPT-4o's
judge-negative responses fail. We analyze the $1{,}317$ responses marked
incorrect by the automatic judge. For each response, a first GPT pass examines
the problem, reference answer, and complete original solver response and
produces a concise diagnostic; a second pass assigns one mutually exclusive
primary category. The diagnostic text is an annotation aid, not evidence of the
solver's unobserved reasoning. Calculation and wrong-method labels require
supporting evidence in the solver's explicit calculations or stated formulas.
Two annotators proficient in Vietnamese high-school mathematics subsequently
review the assignments. These labels characterize observable response failures rather
than latent reasoning mechanisms. We distinguish five categories:
Calculation, an arithmetic or algebraic execution error under an
otherwise valid approach;
Concept, an incorrect interpretation or use of a definition,
property, or theorem;
Response-format, an incomplete or malformed answer, including
multi-part, MCQ/true--false, or truncation errors;
Wrong method, an inapplicable strategy or formula; and
Judge FN, a response considered equivalent to the reference during
error review despite its original negative verdict.

\begin{figure}[H]
\centering
\includegraphics[width=\linewidth]{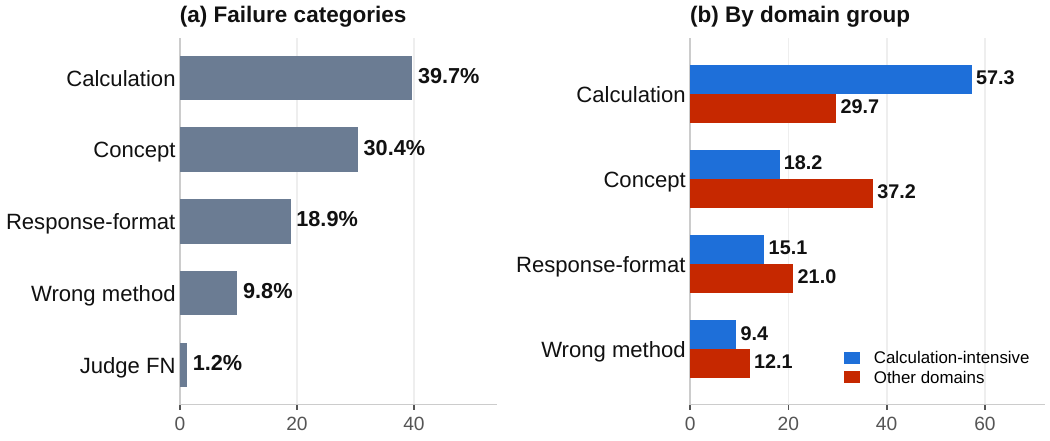}
\caption{\textbf{GPT-4o response-level failure analysis} over the $1{,}317$
judge-negative responses.
\textbf{(a)} Distribution of primary failure categories.
\textbf{(b)} Failure composition among substantive errors, comparing
calculation-intensive domains (Combinatorics/Probability, Coordinate Geometry,
and Statistics) with other domains. Judge-FN cases are excluded from
Panel~(b).}
\label{fig:failure_taxonomy}
\end{figure}

Figure~\ref{fig:failure_taxonomy}a shows that Calculation and conceptual
failures dominate, accounting for $39.7\%$ and $30.4\%$ of judge-negative
responses ($70.1\%$ combined). Response-format and wrong-method failures
account for $18.9\%$ and $9.8\%$, respectively. Only $1.2\%$ ($16$ responses)
are flagged as potential judge false negatives. We retain the frozen automatic
verdicts, leaving GPT-4o accuracy unchanged at $1083/2400=45.1\%$; the analysis
therefore characterizes failure patterns without retrospectively altering the
benchmark score.

Failure composition changes markedly across curriculum
regions. Among substantive errors, calculation failures rise from $29.7\%$ in
other domains to $57.3\%$ in calculation-intensive domains
($+27.6$\,pp), whereas conceptual failures fall from $37.2\%$ to $18.2\%$
($-19.0$\,pp). Response-format and wrong-method failures shift less
($21.0\%\rightarrow15.1\%$ and $12.1\%\rightarrow9.4\%$).
The association between domain group and failure category is substantial
($\chi^{2}(3)=104.2$, $p<10^{-4}$, Cramér's $V=0.28$). Together with RQ1--RQ3, this reveals a second layer of curricular structure:
the benchmark identifies not only where performance degrades, but also
how the observed failures change. Execution errors dominate
calculation-intensive regions, whereas conceptual errors become the largest
category elsewhere. VMathCube thus exposes curriculum-dependent failure
composition in addition to curriculum-dependent accuracy and demand
sensitivity.

\vspace{-9pt}
\section{Conclusion and Implications}
\label{sec:conclusion}
\vspace{-3pt}


\paragraph{Conclusion.}
We introduced \textsc{VMathCube}, a curriculum-grounded benchmark of 2,400 Vietnamese mathematics problems organized by grade, content, and cognitive demand. Evaluation of four LLMs reveals substantial curricular weaknesses hidden by stable aggregate rankings. Under matched curricular support, accuracy declines by approximately 40 percentage points from recognition to comprehension, while recognition-to-application gaps vary by over 60 points across curriculum regions. These findings demonstrate that mathematical capability must be characterized by where models succeed and how performance varies with cognitive demand, beyond a single benchmark score.

\vspace{-6pt}
\paragraph{Implications.}
VMathCube provides researchers and developers with a structured basis for assessing whether model improvements extend across grades, domains, and cognitive demands or remain concentrated in particular regions. Its contribution therefore extends beyond the ranking of the evaluated models: under consistent evaluation protocols, the benchmark can support longitudinal comparisons, targeted error analysis, and model selection for specific curricular requirements. These uses concern mathematical problem-solving performance; instructional effectiveness requires separate evaluation.

\vspace{-6pt}
\paragraph{Data availability.}
The complete VMathCube benchmark, comprising 2,400 problems with reference answers and curriculum annotations, will be publicly available at \url{https://github.com/VietAlpha/VMathCube
}. Source provenance and evaluation protocols will accompany the release to support reproducibility and reuse.

\bibliographystyle{splncs04}
\bibliography{citation}

\end{document}